\documentclass{grounding-template}
\input{compile_compat}
\usepackage{amsmath,amssymb,tabularx,array,colortbl,needspace,enumitem}
\setcitestyle{numbers,square,sort&compress}
\newcommand{\tablehead}[1]{\begin{tabular}[c]{@{}c@{}}#1\end{tabular}}
\newcolumntype{L}[1]{>{\raggedright\arraybackslash}p{#1}}
\definecolor{priorbg}{RGB}{244,247,251}
\definecolor{priorborder}{RGB}{188,206,226}
\definecolor{priorbarA}{RGB}{54,125,189}
\definecolor{priorbarB}{RGB}{46,145,112}
\definecolor{priorbarC}{RGB}{204,122,48}
\newtcolorbox{scenepriorcard}[1]{%
  enhanced,
  colback=priorbg,
  colframe=priorborder,
  boxrule=0.6pt,
  arc=3pt,
  left=4.5pt,right=4.5pt,top=2pt,bottom=2.5pt,
  toptitle=2pt,bottomtitle=2pt,
  colbacktitle=priorborder!45!white,
  coltitle=black!85,
  fonttitle=\footnotesize\bfseries,
  title={#1},
  before skip=3pt,
  after skip=3pt
}
\newcommand{\priorbubble}[3]{%
  \begin{tcolorbox}[
    enhanced,
    colback=white,
    colframe=black!12,
    boxrule=0.45pt,
    arc=3pt,
    borderline west={2pt}{0pt}{#1},
    left=5pt,right=4.5pt,top=1.8pt,bottom=1.8pt,
    before skip=1.5pt,after skip=1.5pt
  ]
  \footnotesize\textbf{\textcolor{#1!85!black}{#2: }}#3
  \end{tcolorbox}%
}
\hypersetup{
  pdftitle={MobileRUA: An Agent Framework for Household Mobile Manipulation},
  pdfauthor={Zetian Song, Yijin Wang, Qize Yu, Yue Chen, Minghua He, Wenxuan Song, Hongming Chen, Yan Qin, Lianrui Fan, Haocheng Tang, Lihui Niu, Shiyu Huang, Xiaofan Li, Haoang Li, Ping Luo, Jiaqi Zhang, Siwei Ma, Wen Gao}
}
\newcommand{\methodname}{MobileRUA}
\newcommand{\bnekfullq}{0.5485}
\newcommand{\bnekfullsr}{42.00}
\newcommand{\bneksubturns}{208.6}
\newcommand{\bneksubtokens}{76.10}
\newcommand{\ablMotionQ}{0.5782}
\newcommand{\ablMotionSR}{45.00}
\newcommand{\ablMotionTurns}{318.5}
\newcommand{\ablMotionTokens}{117.21}
\newcommand{\ablGoalQ}{0.4139}
\newcommand{\ablGoalSR}{25.00}
\newcommand{\ablGoalTurns}{248.4}
\newcommand{\ablGoalTokens}{91.24}
\newcommand{\ablNoTsdfQ}{0.4948}
\newcommand{\ablNoTsdfSR}{35.00}
\newcommand{\ablNoTsdfTurns}{274.2}
\newcommand{\ablNoTsdfTokens}{99.81}
\newcommand{\ablNoMaskQ}{0.5181}
\newcommand{\ablNoMaskSR}{35.00}
\newcommand{\ablNoMaskTurns}{262.8}
\newcommand{\ablNoMaskTokens}{96.18}
\newcommand{\ablNoPriorQ}{0.5490}
\newcommand{\ablNoPriorSR}{40.00}
\newcommand{\ablNoPriorTurns}{251.6}
\newcommand{\ablNoPriorTokens}{90.12}

\makeatletter
\pretocmd{\section}{\Needspace{8\baselineskip}}{}{}
\pretocmd{\subsection}{\if@nobreak\else\Needspace{5\baselineskip}\fi}{}{}
\makeatother

\title{\methodname{}: An Agent Framework for Household\\Mobile Manipulation}
\author[1,\ast]{Zetian~Song}
\author[1,\ast]{Yijin~Wang}
\author[1,\ast]{Qize~Yu}
\author[1]{Yue~Chen}
\author[1]{Minghua~He}
\author[4]{Wenxuan~Song}
\author[7]{Hongming~Chen}
\author[4]{Yan~Qin}
\author[2]{Lianrui~Fan}
\author[1]{Haocheng~Tang}
\author[5]{Lihui~Niu}
\author[2]{Shiyu~Huang}
\author[6]{Xiaofan~Li}
\author[4]{Haoang~Li}
\author[3]{Ping~Luo}
\author[1,\dagger]{Jiaqi~Zhang}
\author[1]{Siwei~Ma}
\author[1]{Wen~Gao}
\affiliation[1]{Peking University}
\affiliation[2]{Tsinghua University}
\affiliation[3]{The University of Hong Kong}
\affiliation[4]{HKUST (GZ)}
\affiliationbreak
\affiliation[5]{Chinese Academy of Sciences}
\affiliation[6]{Zhejiang University}
\affiliation[7]{Sun Yat-sen University}
\contribution[\ast]{Equal contribution}
\contribution[\dagger]{Corresponding author}
\newcommand{\paperlink}[1]{\href{#1}{\texttt{#1}}}
\project{\paperlink{https://kaname-madoka18.github.io/mobilerua-page/}}
\code{\paperlink{https://github.com/kaname-madoka18/MobileRUA}}
\metadata[Hugging Face]{\paperlink{https://huggingface.co/datasets/MobileRUA/MobileRUA-Dataset}}
\titleteaser{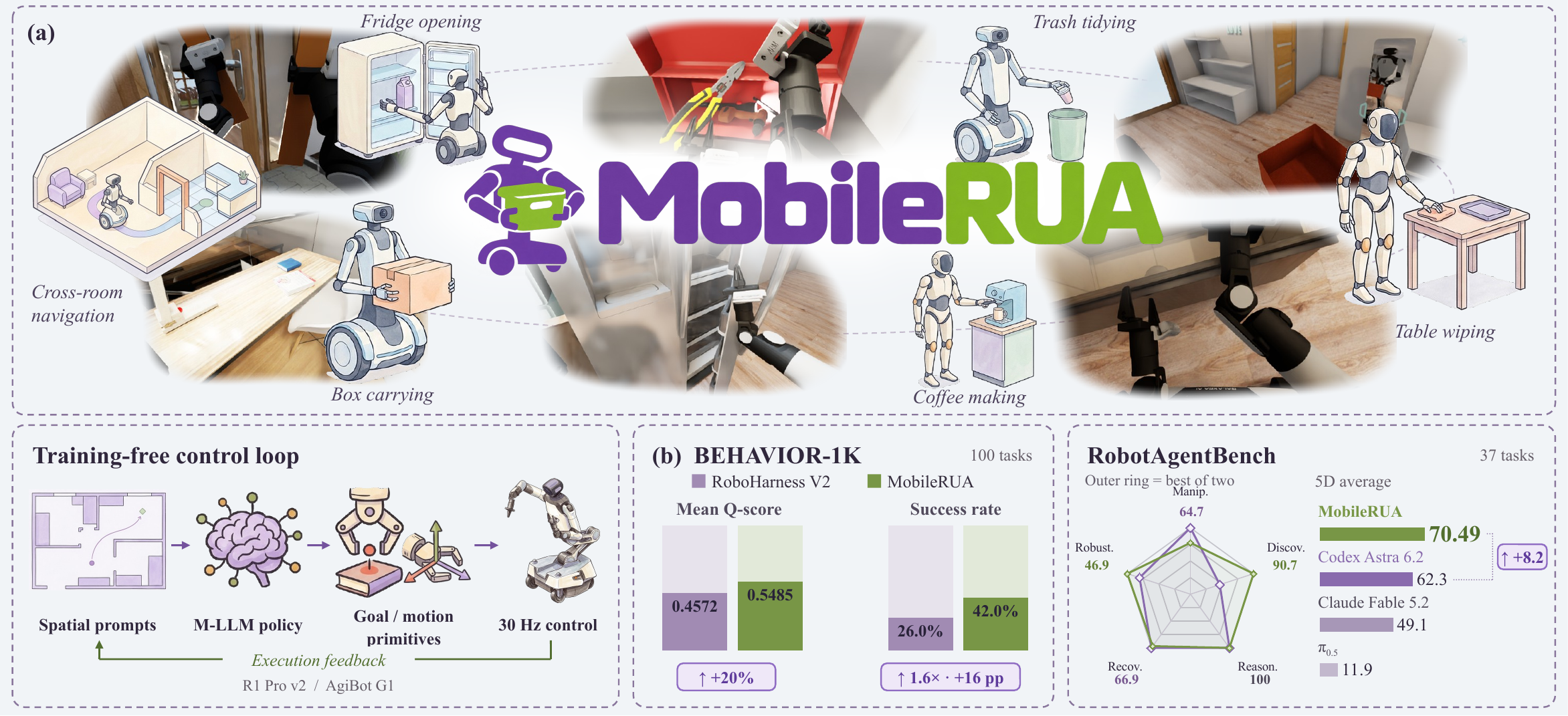}

\renewcommand{\mymaketitle}{%
  \begin{tcolorbox}[enhanced,frame hidden,colback=templatebackground,
    left=0.5cm,right=0.5cm,top=0.20cm,bottom=0.18cm,arc=10pt,
    before skip=0pt,grow to left by=1.5pt,grow to right by=1.5pt]
    \hypersetup{linkcolor=templatetitle,citecolor=templatetitle,urlcolor=templatetitle}%
    \setlength{\parindent}{0pt}\setlength{\parskip}{0pt}%
    {\raggedright\nohyphens
      {\setstretch{1.618}\titlelist\par}
      \vskip 0.12cm\authorlist\par
      \vskip 0.12cm\affiliationlist\par\contributionlist\par}
    \vspace{3pt}
    \noindent\makebox[\linewidth][c]{%
      \includegraphics[width=\dimexpr\linewidth+20pt\relax]{figures/hero.pdf}}\par
    \captionsetup{type=figure,hypcap=false,skip=3pt}
    \caption{\textbf{Zero-shot multi-task mobile manipulation and dual-benchmark performance.} \textbf{(a)}~With one training-free policy, \methodname{} generalizes across everyday tasks (cross-room navigation, fridge opening, box carrying, trash tidying, coffee making, and table wiping) on R1 Pro v2 (B1K) and AgiBot G1 (RAB). \textbf{(b)}~\methodname{} reaches \bnekfullq{} mean Q-score and \bnekfullsr{}\% success rate on 100 B1K tasks, outperforming RoboHarness V2 (0.4572, 26.00\%), and attains a five-dimension average of 70.5 on RAB (+8.2 over top official generalist RUA).}\label{fig:hero}
    \vspace{-3pt}\templatedashedrule
    \vskip 2pt
    {\raggedright\metadatalist\par}
  \end{tcolorbox}%
}

\begin{document}
\raggedbottom
\maketitle
\vspace{0pt}
\phantomsection\addcontentsline{toc}{section}{Abstract}
{\centering\large\sffamily\bfseries Abstract\par}
\begingroup
\fontsize{11pt}{14.4pt}\selectfont
\setlength{\leftskip}{1em}\setlength{\rightskip}{\leftskip}
\setlength{\parfillskip}{0pt plus 0.65\linewidth}
\noindent
Household mobile manipulation alternates between cross-room search and bimanual manipulation. Driving this loop with one multimodal large language model (M-LLM) faces three obstacles: constrained workspaces obscure reachability in egocentric views, slow inference precludes high-frequency control, and local views lose room context. We present \textbf{\methodname{}}, a generalist robot-use agent (RUA) framework coupling spatial prompts, offline language priors, and two-tier primitives. \methodname{} projects single-arm reachability masks onto the head view for stance and arm choice, builds a truncated signed distance field (TSDF) map online via simultaneous localization and mapping (SLAM), and pairs goal-level and motion-level primitives to reduce queries while preserving low-level control. Without per-task training or routing, \methodname{} (GPT-6.2-sol) achieves a \bnekfullq{} Q-score and \bnekfullsr{}\% success rate on 100 BEHAVIOR-1K tasks, exceeding RoboHarness V2 (0.4572, 26.00\%), and reaches a 70.5 five-dimension average on 37 RobotAgentBench tasks, surpassing Codex / Astra 6.2 (62.3).\par
\endgroup

\clearpage
\pdfbookmark[1]{Contents}{contents}
\tableofcontents
\clearpage

\section{Introduction}
\label{sec:intro}

Completing everyday household tasks through closed-loop physical control is a central milestone for embodied intelligence~\cite{huang2026levels}. Unlike tabletop manipulation within a fixed workspace, household environments require an agent to search across multiple rooms to locate targets and then coordinate mobile base positioning, torso posture, and bimanual contact~\cite{wu2026sugar} over extended horizons.

Prior work on long-horizon mobile manipulation largely follows two paradigms. End-to-end vision-language-action (VLA) and world-action model (WAM) policies~\cite{shen2026ld4wam,song2026uniwam} trained via behavior cloning map observation histories directly to short-horizon action chunks~\cite{pi-0,pi-0.5,FastWAM,wang2026openwam}, yet often struggle to generalize across multi-stage closed-loop household tasks. Task-routed systems instead construct libraries of specialized skill policies and route execution by task identifier~\cite{hiphysrsi2026,he2026wam,liang2026a2meas}, relying on per-task or per-group fine-tuning that leaves open how a single system generalizes to unseen tasks without task-specific adaptation. Meanwhile, robot-use agent (RUA) systems that are powered by multimodal large language models (M-LLMs) and invoke motion interfaces or synthesize control programs zero-shot have achieved encouraging progress on tabletop manipulation~\cite{zhang2026unexpected,jia2026agp,chen2026amp1}. Motivated by this progress, we investigate how an RUA system can solve longer-horizon, tightly coupled household mobile manipulation tasks.

Driving long-horizon household mobile manipulation with a single general-purpose M-LLM introduces three core challenges. First, dual-arm workspaces are tightly constrained within large indoor scenes, making it difficult to judge from first-person images alone whether a distant target such as a refrigerator handle or countertop item is currently reachable or requires base repositioning. Second, M-LLM inference is slow and costly, so issuing continuous low-level motor commands or resending full visual histories after every micro-adjustment severely stalls closed-loop execution~\cite{si2026fewer}. Third, egocentric views and bounded dialogue context~\citep[cf.][]{yu2026longr} fail to preserve consistent global spatial awareness across multi-room traversal and frequent occlusions.

To overcome these three bottlenecks within one control loop, we present \textbf{\methodname{}}, a generalist RUA framework that couples multi-scale spatial prompts and lightweight language priors (static natural-language summaries of room connectivity, object locations, and task notes) with switchable two-tier primitives (Figure~\ref{fig:framework}). First, \methodname{} precomputes single-arm forward-kinematics workspaces offline and projects real-time reachability masks onto the head image under the current base and torso posture, enabling the M-LLM to adjust its stance when targets fall outside the masks and select an available arm once a target lies inside a mask (Figure~\ref{fig:framework}a). Second, \methodname{} encapsulates cross-room navigation and point-based grasping as goal-level primitives while preserving low-level motion control via on-demand motion-level primitives, reducing query frequency and delegating continuous motion tracking to onboard controllers. Third, \methodname{} performs online simultaneous localization and mapping (SLAM) during traversal and feeds a top-down view of the resulting truncated signed distance field (TSDF) map to the M-LLM alongside multi-camera views to maintain global spatial perception.

Across two benchmarks, \methodname{} with GPT-6.2-sol solves diverse household tasks zero-shot (Figure~\ref{fig:hero}a) and, without per-task fine-tuning or routing, outperforms prior generalist RUAs (Figure~\ref{fig:hero}b). On BEHAVIOR-1K (B1K)~\cite{li2023behavior1k} across all 100 tasks, \methodname{} reaches a \bnekfullq{} mean task-progress score (Q-score, 0--1) and a \bnekfullsr{}\% success rate (SR), outperforming the generalist RUA baseline RoboHarness V2~\cite{qu2026roboharness}. Across paradigms on official B1K Verified leaderboard entries~\cite{b1k2026leaderboard}, it exceeds the task-routed systems A$^2$-WLA, A$^2$-MEAS~\cite{liang2026a2meas}, and the WAM model pool~\cite{he2026wam} in SR, while trailing the top-ranked HiPhys-RSI~\cite{hiphysrsi2026} (0.6828, 48.20\%), which relies on per-task trained scripts (Table~\ref{tab:main-results}). On RobotAgentBench (RAB)~\cite{mao2026robotagentbench}, it attains a five-dimension average of 70.5 across all 37 tasks, exceeding the top official generalist RUA, Codex / Astra 6.2~\cite{rab2026leaderboard}.

Our main contributions are as follows:
\begin{itemize}[leftmargin=*,nosep,topsep=2pt]
  \item We propose \methodname{}, a generalist RUA framework for long-horizon household tasks that enables a single general-purpose M-LLM to close the loop across multi-room search and bimanual manipulation without per-task fine-tuning or task-ID routing.
  \item We design a multi-scale spatial prompting and two-tier primitive architecture that combines posture-conditioned single-arm reachability masks, online TSDF maps, and lightweight language priors with switchable goal-level and motion-level primitives to bridge global positioning and local contact while retaining low-level motion control and reducing M-LLM queries.
  \item We conduct systematic evaluations across B1K and RAB covering cross-paradigm comparison, backbone comparison, component ablation, and runtime and token profiling. We also release complete model interaction traces to support embodied agent research.
\end{itemize}

\section{Related Work}
\label{sec:related}

\subsection{Agentic Robot Control}

Recent agentic robot control frameworks drive closed-loop manipulation directly with general-purpose M-LLMs. Agentic Robot~\cite{yang2025agentic} decouples high-level planning, skill execution, and temporal visual verification through standardized operating procedures to curb long-horizon error accumulation. More recent systems let M-LLM-based RUA and coding agents~\citep[cf.][]{yu2026codingdino} invoke motion interfaces or synthesize control programs as zero-shot policies~\cite{zhang2026unexpected,si2026pyruacoder10realtimeopenworld}: Agent as Policy~\cite{jia2026agp} and AMP1~\cite{chen2026amp1} demonstrate strong zero-shot performance on tabletop and local manipulation. Expanding to unified RUA harnesses, uni-robot-agent~\cite{zuo2026democratizing} and RoboHarness~\cite{qu2026roboharness} evaluate open and frontier models under shared action interfaces, while ACAP~\cite{he2026acap} introduces asynchronous multi-agent coding to reduce control latency. Unlike tabletop agents in fixed workspaces, \methodname{} unifies an online TSDF map built by cross-room SLAM and posture-conditioned reachability masks within one RUA loop to perform complex household tasks.

\subsection{Mobile Manipulation Policies}

Existing mobile manipulation policies have evolved along two main tracks. The first trains end-to-end VLA and WAM policies~\cite{yu2026affordancevla,you2026affordancewam} via behavior cloning: $\pi_0$~\cite{pi-0} and $\pi_{0.5}$~\cite{pi-0.5} combine flow matching with heterogeneous co-training for generalist control, while Fast-WAM~\cite{FastWAM} and OpenWAM~\cite{wang2026openwam} incorporate video prediction and world-model pretraining to capture action dynamics. Because these policies map observation histories directly to short-horizon actions, their closed-loop generalization remains limited over multi-room household horizons. The second track builds task-routed systems that dispatch multi-policy libraries by task identifier. On BEHAVIOR-1K, A$^2$-WLA and A$^2$-MEAS~\cite{liang2026a2meas} pair task-ID routing with diagnostic error recovery over policy libraries, He et al.~\cite{he2026wam} fine-tune a Cosmos-3 world-action model pool with 17 task-group and 4 skill-specific low-rank adaptation (LoRA) weights under progress-aware dynamic routing, and HiPhys-RSI~\cite{hiphysrsi2026} refines task-specific scripts and policy cards. Hybrid coding and learned-policy pipelines~\cite{zhou2026roboaware} follow a similar pattern on RobotAgentBench~\cite{mao2026robotagentbench}. Although effective on target tasks, per-task or per-group specialization leaves zero-shot generalization to unseen tasks untested.

\subsection{Long-Horizon Household Benchmarks}

To evaluate closed-loop household competence, BEHAVIOR-1K~\cite{li2023behavior1k} grounds its activity suite in human time-use surveys, curating 1,000 everyday household tasks spanning multi-room tidying, cleaning, and cooking across 50 interactive scenes. Its design formalizes initial configurations and terminal goal conditions in BEHAVIOR Domain Definition Language (BDDL) predicate logic over OmniGibson physics, capturing articulated, deformable, fluid, and thermal state transitions and measuring progress by fractional predicate satisfaction (Q-score) alongside complete episode success. Extending evaluation toward open-world autonomy beyond isolated manipulation, RobotAgentBench~\cite{mao2026robotagentbench} builds benchmark scenarios through an agent-assisted real-to-sim pipeline across 50 household layouts spanning atomic, short-horizon, long-horizon, and open-ended tasks, decomposing autonomous capability across Manipulation, Task Discovery, Context Reasoning, Failure Recovery, and Disturbance Robustness.

\section{The \methodname{} Framework}
\label{sec:method}

\subsection{Hierarchical Closed-Loop Control}

\begin{figure}[htbp]
  \centering
  \includegraphics[width=\textwidth]{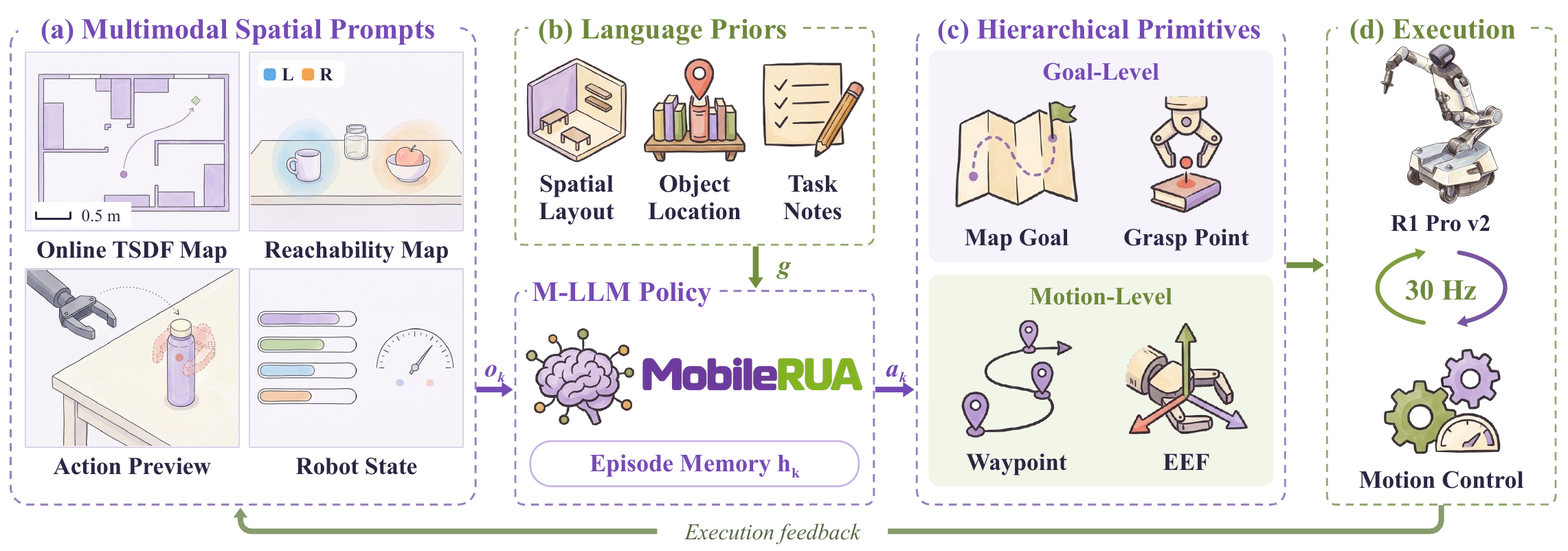}
  \caption{\textbf{Overview of \methodname{}.} (a)~Multimodal spatial prompts bound to same-frame robot state, (b)~pre-extracted language priors and M-LLM-based RUA policy $\pi$, (c)~goal-level and motion-level hierarchical primitives, and (d)~the high-frequency control loop (e.g., 30~Hz) coupled with the event-driven decision loop. At inference time, \methodname{} operates strictly from live observations, language priors, and measured controller feedback.}
  \label{fig:framework}
\end{figure}

\methodname{} organizes multimodal spatial observations, hierarchical action primitives, and measured execution feedback into a single closed-loop control architecture. Given a natural-language task instruction $g$, at decision step $k$ the M-LLM-based RUA policy $\pi$ reads the current observation $o_k$ and episode interaction history $h_k$ to issue a parameterized primitive call:
\begin{equation}
  a_k = \pi(g, o_k, h_k).
\end{equation}
Figure~\ref{fig:framework} illustrates this modular division: the M-LLM policy decides what to do and where to act from, onboard navigation and manipulation controllers translate $a_k$ into continuous motor commands, and physical execution returns updated observations and status receipts.

To curb M-LLM query overhead while preserving low-level motion control, \methodname{} exposes both goal-level and motion-level primitives directly to the policy (Table~\ref{tab:interfaces}). Goal-level primitives let the policy specify goals via map coordinates, base headings, or grasp points, offloading collision-aware route planning and approach trajectory generation to onboard controllers. Motion-level primitives instead expose waypoints, raw base velocities, delta end-effector (EEF) poses, torso targets, gripper force commands, and joint-state commands so the policy retains fine-grained motion control for contact adjustment, gripper regulation, torso reconfiguration, and obstruction clearing. For instance, the policy can select a working stance on the online TSDF map, plan and execute a point-based grasp followed by closure and lifting, and switch to contact-point reselection, torso adjustment, or incremental base stepping whenever new observations indicate obstruction.

\begin{table}[htbp]
  \centering\small
  \caption{\textbf{Two-tier primitive responsibilities.} Both tiers are callable by the RUA policy, pairing goal-level intent specification with fine-grained motion control.}
  \label{tab:interfaces}
  \setlength{\tabcolsep}{4pt}
  \renewcommand{\arraystretch}{1.10}
  \begin{tabular*}{\linewidth}{@{\extracolsep{\fill}}llll@{}}
    \toprule
    \tablehead{Tier} & \tablehead{Navigation} & \tablehead{Manipulation} & \tablehead{Policy Specifies} \\
    \midrule
    Goal-level & Map goal, heading & Grasp point & Task-level goals \\
    Motion-level & Waypoints, direct velocity & Delta EEF, torso, gripper, joints & Fine-grained motion sequences \\
    \bottomrule
  \end{tabular*}
\end{table}

This control loop runs at two timescales. During execution, onboard controllers read proprioceptive states at high control frequency (e.g., 30~Hz) to update motor commands and monitor target arrival, physical contact, or stagnation. Once a primitive finishes or encounters obstruction, the host pauses physics stepping and returns a fresh observation together with a concise execution receipt reporting whether the target was reached. Detailed diagnostics remain accessible on demand before the next action is queried. Task context persists across turns within an episode. A failed primitive terminates only the current call, and the policy replans from the measured state~\cite{qian2026activemoma}. Overall episode completion is judged solely by the native benchmark evaluator. Low-level navigation and contact execution configurations are detailed in Appendix~\ref{app:config}.

\subsection{Multimodal Spatial Prompts}

Long-horizon household manipulation requires coherent spatial perception~\cite{yu2026groundingpi,yu2026groundanything} across global cross-room layout, single-arm workspace limits, and local contact geometry. To enable the M-LLM to understand spatial relationships across scales~\cite{wei2026zoomlynx}, \methodname{} provides three types of spatial information as multimodal spatial prompts: an online global map, single-arm reachability masks, and local contact-point geometry.

At the global scale, \methodname{} obtains the camera pose $T^M_C$ from head RGB-D streams via ORB-SLAM3~\cite{campos2021orbslam3} and combines joint states with forward kinematics (FK) to compute the camera-to-base transform $T^B_C$, yielding the SLAM-estimated map-frame base pose:
\begin{equation}
  T^M_B = T^M_C (T^B_C)^{-1},
\end{equation}
where $M$, $B$, and $C$ denote the map, base, and camera coordinate frames, respectively. To safeguard mapping accuracy against visual tracking drift, \methodname{} continuously compares the incremental SLAM base-pose change against the relative displacement integrated from measured base joint velocities over the same interval. When the discrepancy exceeds a consistency threshold, SLAM is flagged as drifted, the local map origin is reinitialized, and all navigation targets defined in the previous map frame are cleared. Depth frames passing this localization consistency check are fused into an online TSDF map and rendered into a top-down map view for room-level navigation and stance selection.

At the workspace scale, \methodname{} overlays left-arm and right-arm reachability masks onto the head RGB image. We precompute single-arm FK workspaces and query them online under the measured base and torso posture, projecting reachable 3D regions into the current head view. Targets falling outside both masks prompt the policy to reposition the base or adjust torso height first, whereas coverage by the blue (left) or orange (right) mask guides manipulation with the corresponding arm.

At the contact scale, given a target point selected by the policy on the head image, the grasp planning tool back-projects that pixel onto the depth surface, proposes candidate EEF poses based on inverse kinematics (IK) reachability and gripper-object geometry, and renders the target gripper preview onto the head image (Figure~\ref{fig:framework}a) for pre-execution verification. For routine decision turns, \methodname{} packs the annotated head image, top-down TSDF map, and left/right wrist images into a unified $2\times2$ view. Detailed visual prompt implementations and platform-specific interfaces are given in Appendices~\ref{app:config} and~\ref{app:inputs}.

\subsection{Language-Based Task Priors}

Compared with single-step tabletop tasks, long-horizon household tasks require prior knowledge that is difficult to derive from self-exploration and live observation alone. To bridge this gap, \methodname{} uses an M-LLM offline, once per task, to extract lightweight natural-language task priors from training demonstrations~\citep[for random access to robot video, see][]{song2026rethinking} and appends them to the task instruction. As illustrated in the example card below for representative tasks, these priors span three categories: \emph{spatial layout} describing room topology including door swing directions to guide early exploration, \emph{object location} indicating where target items or containers sit relative to major appliances to avoid blind search, and \emph{task notes} specifying appliance operation or gentle placement rules.

At evaluation time, the policy has no access to demonstrations and receives only this static text summary. These priors supply high-level semantic guidance without any 3D pose coordinates, scripted trajectories, or hard-coded controller macros, leaving navigation and manipulation decision making to the M-LLM policy. Concrete prompt templates and archived trace formats are detailed in Appendix~\ref{app:inputs}.

\begin{scenepriorcard}{Representative Natural-Language Task Priors (No Coordinates or Scripts)}
\priorbubble{priorbarA}{Spatial Layout}{``Neither the car trunk nor the house door is locked, so push them open directly. The door swings inward into the house, meaning pushing from the garage opens it into the combined living room and kitchen with no partition door in between.''}
\priorbubble{priorbarB}{Object Location}{``The hinged jar sits inside the upper cabinet above the stove and microwave, at the edge directly over the microwave,'' and ``The kitchen contains a black oven built into a tall floor cabinet next to a white floor-standing refrigerator.''}
\priorbubble{priorbarC}{Task Notes}{``Place bowl 1 inside the selected kitchen sink, release it, and confirm it rests stably. Set it down gently or the bowl will shatter,'' and ``The toolbox has no latch and opens directly by pushing the lid upward.''}
\end{scenepriorcard}

\section{Experiments}
\label{sec:results}

We evaluate \methodname{} across long-horizon household manipulation benchmarks to answer four questions:
\begin{itemize}[leftmargin=*,nosep,topsep=2pt]
  \item How does a single generalist RUA perform against prior end-to-end baselines and task-routed systems across household benchmarks (Section~\ref{sec:main-results})?
  \item How do spatial prompts and two-tier primitives affect the agent's coordination of cross-room transport and bimanual manipulation over long horizons (Section~\ref{sec:behavior})?
  \item How does upgrading the M-LLM backbone change task progress and multi-dimensional capabilities under fixed interfaces (Section~\ref{sec:model-effects})?
  \item How much does each component in \methodname{} contribute to closed-loop household performance (Section~\ref{sec:ablation})?
\end{itemize}

\subsection{Task Suites and Episode Protocols}
\label{sec:setup}

Following the official B1K evaluation protocol~\cite{b1k2026evaluation}, we evaluate \methodname{} in BEHAVIOR / OmniGibson v3.9.1 on the R1 Pro v2 mobile manipulator (30~Hz) across all 100 household tasks (\texttt{T00}--\texttt{T99}) with one episode per task (public instance 301, per-task seed $202611050+10000t$ for task index $t$), and use the first 20 tasks (\texttt{T00}--\texttt{T19}) for controlled backbone comparisons and single-factor ablations. Our primary configuration uses GPT-6.2-sol and is compared against GPT-6.1-sol (both configured with medium reasoning effort), invoking the shared primitive library zero-shot under episode-persistent context and a filesystem sandbox without per-task training or routing. We report the official Q-score (terminal task progress, 0--1) and SR (\%). Episodes reaching the wall-clock cutoff are scored by their native terminal state. Execution budgets are documented in Appendix~\ref{app:config}, and model input formats are detailed in Appendix~\ref{app:inputs}.

On RAB, we follow the official five-dimension evaluation protocol~\cite{mao2026robotagentbench} and analyze all 37 household tasks (18 Manipulation, 4 Discovery, 4 Reasoning, 5 Recovery, and 6 Robustness). In Table~\ref{tab:rab-leaderboard}, we report the evaluation across all 37 tasks over 100 initial states (averaged within each task before taking the equal-weight mean across the five dimensions), whereas our cross-backbone comparison uses the strictly paired set of 37 common initial states, one per task (per-task paired scores are listed in Appendix~\ref{app:scores}).

\subsection{Main Benchmark Comparisons}
\label{sec:main-results}

We group B1K methods in Table~\ref{tab:main-results} into two categories: task-routed systems that employ task-dependent models and scripts, and generalist RUA systems operating with one shared model configuration and prompt structure.

\begin{table}[htbp]
  \centering\small
  \caption{\textbf{Main results across all 100 tasks on B1K.} \methodname{} substantially outperforms the generalist RUA baseline RoboHarness V2 and surpasses several task-routed systems. $^{\ast}$Computed from public trajectories~\cite{qu2026roboharness}.}
  \label{tab:main-results}
  \setlength{\tabcolsep}{5pt}
  \begin{tabularx}{\textwidth}{@{}>{\raggedright\arraybackslash}XL{.42\linewidth}rr@{}}
    \toprule
    \tablehead{Method} & \tablehead{Paradigm} & \tablehead{Q-score $\uparrow$} & \tablehead{SR (\%) $\uparrow$} \\
    \midrule
    \multicolumn{4}{@{}l}{Task-Routed Systems} \\
    A$^2$-WLA~\cite{b1k2026leaderboard,liang2026a2meas} & Task-subset policy library with task-ID routing & 0.4951 & 30.95 \\
    A$^2$-MEAS~\cite{b1k2026leaderboard,liang2026a2meas} & Policy library with MetaBrain diagnostic routing & 0.4975 & 32.05 \\
    WAM model pool~\cite{b1k2026leaderboard,he2026wam} & 17 task groups and 4 skill LoRA routers & 0.6155 & 41.20 \\
    HiPhys-RSI~\cite{b1k2026leaderboard,hiphysrsi2026} & Per-task trained scripts and policy-card routing & \textbf{0.6828} & \textbf{48.20} \\
    \midrule
    \multicolumn{4}{@{}l}{Generalist RUA Systems} \\
    RoboHarness V2$^{\ast}$~\cite{qu2026roboharness} & Zero-shot M-LLM agent & 0.4572 & 26.00 \\
    \textbf{\methodname{}} & Zero-shot M-LLM agent & \textbf{\bnekfullq{}} & \textbf{\bnekfullsr{}} \\
    \bottomrule
  \end{tabularx}
\end{table}

Table~\ref{tab:main-results} shows that \textbf{\methodname{} leads the generalist RUA baseline} and surpasses several task-routed systems across all 100 B1K tasks, achieving \bnekfullq{} mean Q-score and \bnekfullsr{}\% SR. Compared with RoboHarness V2 (0.4572 Q-score, 26.00\% SR), \methodname{} improves mean Q-score by +0.0913 and SR by +16.00 percentage points, scoring higher on 36 tasks, tying on 45, and scoring lower on 19. Compared across paradigms with official Verified leaderboard entries (evaluated by the organizers on their test splits), \methodname{} outperforms A$^2$-WLA (0.4951 and 30.95\%) and A$^2$-MEAS (0.4975 and 32.05\%) on both metrics. It slightly exceeds the 17-group LoRA-routed WAM model pool in SR (\bnekfullsr{}\% vs.\ 41.20\%), although its Q-score is lower (\bnekfullq{} vs.\ 0.6155), and it trails the top-ranked HiPhys-RSI (0.6828 and 48.20\%), which relies on per-task trained scripts.

On RAB, we compare our 37-task, 100-initial-state evaluation of \methodname{} against the official public leaderboard~\cite{rab2026leaderboard} (Table~\ref{tab:rab-leaderboard}, ordered ascending by five-dimension average).

\begin{table}[htbp]
  \centering\small
  \caption{\textbf{Main results on RAB across five capability dimensions.} \methodname{} achieves the highest five-dimension average among all compared systems. $^{\dagger}$Official public leaderboard snapshot.}
  \label{tab:rab-leaderboard}
  \setlength{\tabcolsep}{4.5pt}
  \renewcommand{\arraystretch}{1.02}
  \begin{tabularx}{\textwidth}{@{}Xrrrrrr@{}}
    \toprule
    \tablehead{System / Model} & \tablehead{Manip.\\$\uparrow$} & \tablehead{Discov.\\$\uparrow$} & \tablehead{Reason.\\$\uparrow$} & \tablehead{Recov.\\$\uparrow$} & \tablehead{Robust.\\$\uparrow$} & \tablehead{Avg.\\$\uparrow$} \\
    \midrule
    \multicolumn{7}{@{}l}{Official Public Leaderboard$^{\dagger}$ (0--100 percentage scale)} \\
    MolmoAct2 & 4.3 & 1.7 & 5.0 & 2.7 & 2.4 & 3.2 \\
    LingBot-VA & 5.0 & 1.5 & 3.3 & 5.4 & 4.2 & 3.9 \\
    $\tau$0 / low-level & 7.7 & 0.6 & 1.7 & 3.5 & 7.8 & 4.3 \\
    LingBot-VLA2 & 6.5 & 0.3 & 1.7 & 6.6 & 10.2 & 5.1 \\
    X-VLA & 9.9 & 0.4 & 5.0 & 6.8 & 7.6 & 5.9 \\
    HY-VLA & 10.6 & 1.0 & 15.0 & 3.3 & 7.6 & 7.5 \\
    OpenWAM-Alpha & 13.4 & 1.2 & 15.0 & 4.6 & 8.6 & 8.6 \\
    Galaxea G0.5 & 11.0 & 1.5 & 25.0 & 9.3 & 8.1 & 11.0 \\
    $\pi$0.5 & 13.1 & 1.2 & 16.7 & 20.3 & 8.1 & 11.9 \\
    Xiaomi Robotics-1 & 18.1 & 0.5 & 15.8 & 5.8 & 21.6 & 12.4 \\
    InternVLA-A1.5 & 11.3 & 0.7 & 10.8 & 23.2 & 44.2 & 18.0 \\
    Dream-1 / Zero-shot & 14.3 & -- & 18.8 & 36.9 & 26.4 & 19.3 \\
    Codex / GPT-6 Astra & 32.4 & 35.2 & 38.3 & 22.0 & 27.1 & 31.0 \\
    Claude Code / Opus 5.5 & 20.6 & 24.5 & 60.0 & 44.2 & 17.1 & 33.3 \\
    Antigravity CLI / Gemini 4 Argon & 29.2 & 36.5 & 80.0 & 27.8 & 25.0 & 39.7 \\
    Codex / GPT-6 Astra (10 RSI rounds) & 36.8 & 33.3 & 63.3 & 31.4 & 46.5 & 42.3 \\
    Antigravity CLI / Gemini 4 Carbon & 35.4 & 32.3 & 75.0 & 28.5 & \textbf{63.3} & 46.9 \\
    Codex + InternVLA-A1.5 & 42.5 & 37.2 & 73.3 & 38.6 & 50.8 & 48.5 \\
    Claude Code / Fable 5.2 & 36.4 & 44.4 & 80.0 & 44.9 & 40.0 & 49.1 \\
    Codex / Astra 6.2 & \textbf{64.7} & 42.2 & \textbf{100.0} & \textbf{66.9} & 37.8 & 62.3 \\
    \midrule
    \textbf{\methodname{} / GPT-6.2-sol} & 50.1 & \textbf{90.7} & \textbf{100.0} & 64.7 & 46.9 & \textbf{70.5} \\
    \bottomrule
  \end{tabularx}
\end{table}

As shown in the bottom row of Table~\ref{tab:rab-leaderboard}, \textbf{\methodname{} leads all compared RAB systems}, attaining a five-dimension average of 70.5 and outperforming the top official generalist RUA, Codex / Astra 6.2 (62.3), by 8.2 points while exceeding end-to-end VLA and WAM baselines (3.2--19.3) by a wide margin. Across individual dimensions, \methodname{} establishes a substantial lead on Discovery (90.7 vs.\ the best official score of 44.4) and achieves a full score on Reasoning (100.0, tied with Codex / Astra 6.2). Meanwhile, it trails the best official entries on Manipulation (50.1 vs.\ 64.7), Recovery (64.7 vs.\ 66.9), and Robustness (46.9 vs.\ 63.3), leaving headroom in fine contact control and disturbance handling.

\subsection{Long-Horizon Trajectory Analysis}
\label{sec:behavior}

\begin{figure}[htbp]
  \centering
  \includegraphics[width=\textwidth]{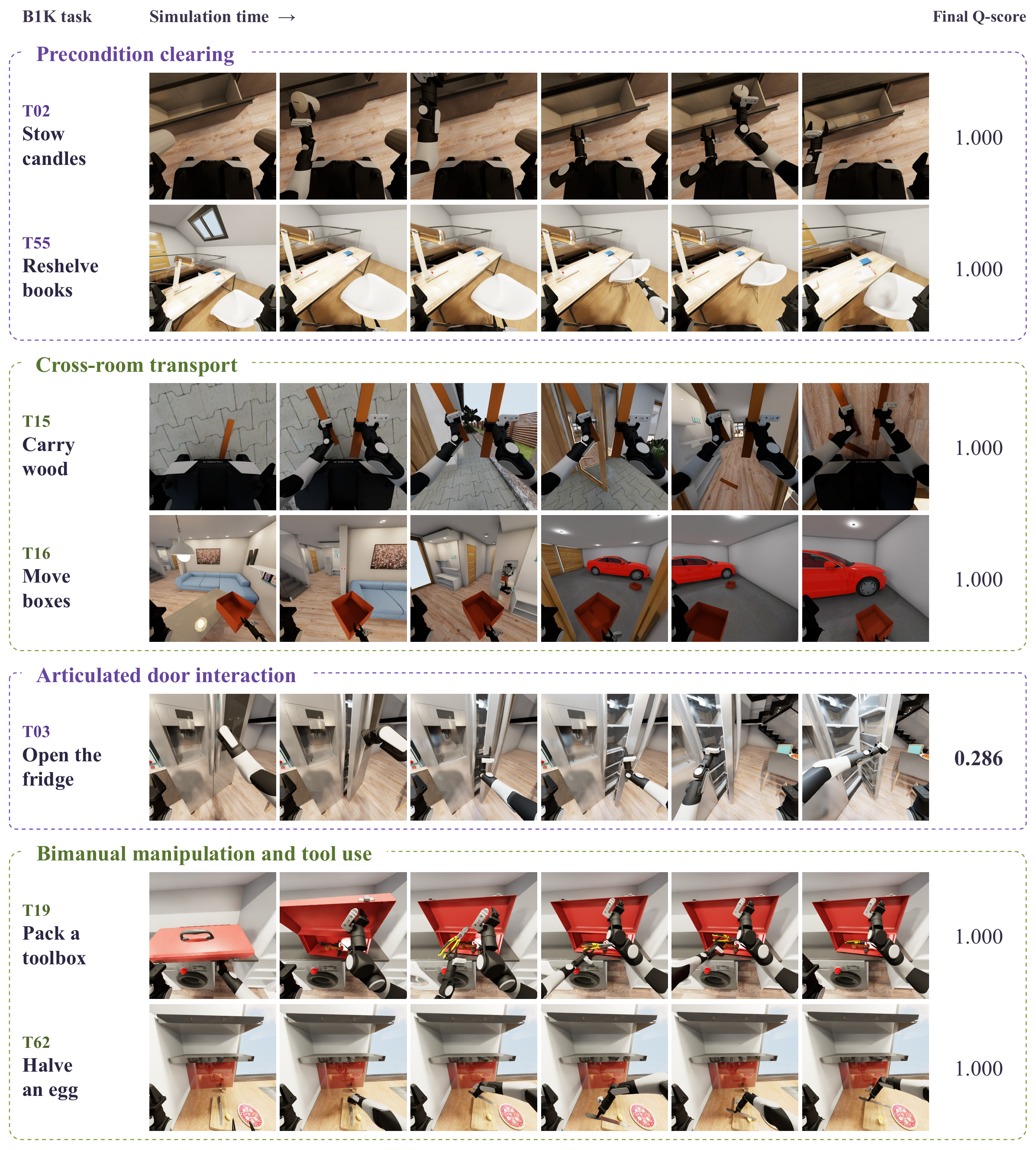}
  \caption{\textbf{Seven long-horizon household manipulation trajectories.} Rows from top to bottom show GPT-6.2-sol rollouts for \texttt{T02}, \texttt{T55}, \texttt{T15}, \texttt{T16}, \texttt{T03}, \texttt{T19}, and \texttt{T62}, illustrating four behavioral capabilities: precondition clearing (\texttt{T02}, \texttt{T55}), cross-room loaded transport (\texttt{T15}, \texttt{T16}), articulated door interaction (\texttt{T03}), and bimanual or tool-mediated manipulation (\texttt{T19}, \texttt{T62}).}
  \label{fig:trajectories}
\end{figure}

To examine how \methodname{} coordinates spatial prompts and two-tier primitives over extended horizons, we analyze seven representative trajectories that illustrate four behavioral capabilities (Figure~\ref{fig:trajectories}).

\paragraph{Precondition Clearing and Workspace Preparation (\texttt{T02}, \texttt{T55}).}
Multi-step household manipulation often requires clearing or repositioning physical obstructions or freeing an occupied gripper rather than repeating an infeasible approach. In \texttt{T02} (\texttt{putting\_away\_Halloween\_decorations}), when both grippers hold candles in front of a barely ajar drawer, the policy temporarily sets the left-hand candle onto the cabinet top, pulls the drawer fully open with its freed left arm, and places both candles inside sequentially. In \texttt{T55} (\texttt{re\_shelving\_library\_books}), when attempting to approach a desk blocked by a chair, the policy decides to push the chair aside with its right arm before navigating back to grasp the book. These behaviors show that the policy can resolve physical blockages through multi-step preparation sequences.

\paragraph{Cross-Room Loaded Transport (\texttt{T15}, \texttt{T16}).}
Cross-room transport couples global map navigation and bimanual load retention. Episode \texttt{T15} (\texttt{bringing\_in\_wood}) requires carrying two wooden boards simultaneously through a doorway into the corridor, while in \texttt{T16} (\texttt{moving\_boxes\_to\_storage}) the policy transports a second living-room box down the hallway into the garage to stack atop the first box. Across both episodes, the policy preserves grip state and avoids obstacles throughout base traversal until the robot reaches the target zone.

\paragraph{Articulated-Door Contact Switching (\texttt{T03}).}
Operating articulated appliances requires adapting contact directions as joint angles evolve rather than merely reaching a static pose. During refrigerator opening in \texttt{T03} (\texttt{cleaning\_up\_plates\_and\_food}), the right arm first pulls the outer handle to crack the sealed door open. As the door opens, the policy reads the updated image, reaches into the gap to push against the inner door face, and then switches to the left arm to swing the door wide open. This sequence demonstrates multi-stage contact-mode switching guided by visual feedback.

\paragraph{Asymmetric Bimanual Coordination and Tool Use (\texttt{T19}, \texttt{T62}).}
Tightly coupled bimanual and tool-mediated tasks test asymmetric arm assignment~\cite{liang2026a3d} and visual state verification. When packing a toolbox in \texttt{T19} (\texttt{outfit\_a\_basic\_toolbox}), the right arm holds the unlatched lid open while the left arm inserts yellow-handled pliers into the compartment and retracts only after a fresh head image confirms the pliers rest inside. Episode \texttt{T62} (\texttt{halve\_an\_egg}) demonstrates handheld tool control: the right arm grasps a long knife, aligns the blade over an egg on the cutting board, and presses downward until the subsequent head view reveals the sliced yolk cross-section.

\subsection{Effect of the M-LLM Backbone}
\label{sec:model-effects}

To test how M-LLM capability translates into physical task progress under identical interfaces, we hold \methodname{}'s spatial prompts, primitive library, and platform controllers fixed and compare GPT-6.1-sol against GPT-6.2-sol on \texttt{T00}--\texttt{T19} (instance 301, identical per-task seeds) for B1K and on the 37 paired common initial states for RAB (Table~\ref{tab:model-effects}).

\begin{table}[htbp]
  \centering\small
  \caption{\textbf{Effect of the M-LLM backbone under fixed \methodname{} interfaces.} Upgrading from GPT-6.1-sol to GPT-6.2-sol improves every aggregate metric across both B1K (\texttt{T00}--\texttt{T19}) and RAB ($^{\ddagger}$37 paired initial states).}
  \label{tab:model-effects}
  \setlength{\tabcolsep}{5pt}
  \begin{tabular}{@{}lrr@{}}
    \toprule
    \tablehead{Metric $\uparrow$} & \tablehead{GPT-6.1-sol} & \tablehead{GPT-6.2-sol} \\
    \midrule
    \multicolumn{3}{@{}l}{B1K: native task evaluation (\texttt{T00}--\texttt{T19})} \\
    Mean Q-score & 0.3931 & \textbf{0.6448} \\
    SR (\%) & 25.00 & \textbf{50.00} \\
    \midrule
    \multicolumn{3}{@{}l}{RAB$^{\ddagger}$: percentage score (37 paired initial states)} \\
    Manipulation (18 tasks) & 29.49 & \textbf{49.17} \\
    Discovery (4 tasks) & 22.50 & \textbf{96.15} \\
    Reasoning (4 tasks) & 75.00 & \textbf{100.00} \\
    Recovery (5 tasks) & 28.77 & \textbf{62.94} \\
    Robustness (6 tasks) & 25.34 & \textbf{37.76} \\
    Five-dimension average & 36.22 & \textbf{69.20} \\
    \bottomrule
  \end{tabular}
\end{table}

Upgrading the M-LLM backbone from GPT-6.1-sol to GPT-6.2-sol yields consistent gains across every evaluation dimension (Table~\ref{tab:model-effects}). On B1K \texttt{T00}--\texttt{T19}, mean Q-score increases from 0.3931 to 0.6448 (+0.2518) and SR doubles from 25.00\% (5/20) to 50.00\% (10/20), with GPT-6.2-sol scoring higher on 9 tasks and tying on the remaining 11 tasks. On the 37 paired RAB initial states, the five-dimension average rises from 36.22 to 69.20 (+32.98 points; higher on 21, tied on 13, lower on 3), led by gains of +73.65 percentage points on Discovery and +34.17 on Recovery. Per-task scores are detailed in Appendix~\ref{app:scores}.

\subsection{Component Ablation on B1K}
\label{sec:ablation}

We follow the 20-task B1K protocol in Section~\ref{sec:setup} (\texttt{T00}--\texttt{T19}, instance 301, identical seeds with GPT-6.2-sol) and disable one component at a time (Table~\ref{tab:ablation}).

\begin{table}[htbp]
  \centering\footnotesize
  \caption{\textbf{Component ablations on B1K (\texttt{T00}--\texttt{T19}).} Mean task progress (Q-score), success rate (SR), decision turns, and total token consumption per episode under single-component removals.}
  \label{tab:ablation}
  \setlength{\tabcolsep}{2.5pt}
  \begin{tabular*}{\linewidth}{@{\extracolsep{\fill}}lcccccrrrr@{}}
    \toprule
    \tablehead{Variant} & \tablehead{TSDF} & \tablehead{Mask} & \tablehead{Prior} & \tablehead{Goal} & \tablehead{Motion} & \tablehead{Q $\uparrow$} & \tablehead{SR (\%) $\uparrow$} & \tablehead{Turns $\downarrow$} & \tablehead{Tokens (M) $\downarrow$} \\
    \midrule
    Goal-Level Only & \checkmark & \checkmark & \checkmark & \checkmark & $\times$ & \ablGoalQ{} & \ablGoalSR{} & \ablGoalTurns{} & \ablGoalTokens{} \\
    Motion-Level Only & \checkmark & \checkmark & \checkmark & $\times$ & \checkmark & \ablMotionQ{} & \ablMotionSR{} & \ablMotionTurns{} & \ablMotionTokens{} \\
    w/o Online TSDF & $\times$ & \checkmark & \checkmark & \checkmark & \checkmark & \ablNoTsdfQ{} & \ablNoTsdfSR{} & \ablNoTsdfTurns{} & \ablNoTsdfTokens{} \\
    w/o Reachability Mask & \checkmark & $\times$ & \checkmark & \checkmark & \checkmark & \ablNoMaskQ{} & \ablNoMaskSR{} & \ablNoMaskTurns{} & \ablNoMaskTokens{} \\
    w/o Language Priors & \checkmark & \checkmark & $\times$ & \checkmark & \checkmark & \ablNoPriorQ{} & \ablNoPriorSR{} & \ablNoPriorTurns{} & \ablNoPriorTokens{} \\
    \rowcolor{black!6}\textbf{\methodname{}} & \checkmark & \checkmark & \checkmark & \checkmark & \checkmark & \textbf{0.6448} & \textbf{50.00} & \textbf{\bneksubturns{}} & \textbf{\bneksubtokens{}} \\
    \bottomrule
  \end{tabular*}
\end{table}

Comparing all single-component removals against full \methodname{} in Table~\ref{tab:ablation} confirms that \textbf{both primitive tiers, spatial prompts, and language priors contribute substantially to completion and query efficiency} on B1K. Restricting the policy to \emph{Goal-Level Only} (\ablGoalQ{} Q-score, \ablGoalSR{}\% SR vs.\ 0.6448 and 50.00\%) causes the steepest performance drop ($-0.2309$ Q-score and $-25.00$ percentage points SR) and increases decision count to \ablGoalTurns{} turns (\ablGoalTokens{}M tokens vs.\ \bneksubturns{} turns and \bneksubtokens{}M tokens) because removing motion-level primitives eliminates direct base stepping, torso posture adjustment, and local obstruction recovery. Conversely, restricting execution to \emph{Motion-Level Only} (\ablMotionQ{} Q-score, \ablMotionSR{}\% SR) requires \ablMotionTurns{} decision turns and \ablMotionTokens{}M tokens per episode. Relative to this variant, combining both tiers reduces decision turns by 34.5\% and total tokens by 35.1\% while raising Q-score by 0.0666. Disabling spatial prompts degrades both task completion and query efficiency: \emph{w/o Online TSDF} drops to \ablNoTsdfQ{} Q-score and \ablNoTsdfSR{}\% SR (\ablNoTsdfTurns{} turns, \ablNoTsdfTokens{}M tokens) without top-down layout cues, while \emph{w/o Reachability Mask} drops to \ablNoMaskQ{} and \ablNoMaskSR{}\% (\ablNoMaskTurns{} turns, \ablNoMaskTokens{}M tokens) without single-arm workspace feedback. Finally, removing \emph{Language Priors} lowers performance noticeably by 0.0958 Q-score and 10.00 percentage points SR (\ablNoPriorQ{} and \ablNoPriorSR{}\%, requiring \ablNoPriorTurns{} turns and \ablNoPriorTokens{}M tokens), confirming that static room and object cues complement live spatial prompts during long-horizon exploration.

\section{Limitations and Discussion}
\label{sec:discussion}

\paragraph{Inference Latency and Control Frequency.}
Because closed-loop control depends on M-LLM inference latency, current RUA policies would still face severe control response delays when deployed in real-world homes. Inference cost constraints also confine model querying to low-frequency decisions rather than continuous real-time servoing: across the 100 B1K tasks, \methodname{} (GPT-6.2-sol) averages 276.5 decision turns and 101.51M total tokens per episode (367.1K tokens/decision, including 4.38K uncached input and 201.5 output tokens/decision), spending 128.2 minutes waiting on M-LLM inference out of a 170.7-minute average wall-clock episode duration (Appendix~\ref{app:efficiency}). In addition, 29 of 100 B1K tasks reach the wall-clock cutoff. Achieving the high-frequency closed-loop responsiveness needed for real-robot deployment~\cite{yang2026towards} will require asynchronous inference optimization alongside model compression.

\paragraph{Contact-Rich Manipulation.}
Currently, \methodname{} relies solely on visual observations, language inputs, and joint proprioception without tactile or contact-force sensing, leaving complex contact and force-regulated manipulation as a major bottleneck. In our evaluations, the policy struggles to recover immediately after colliding with obstacles and exhibits low first-attempt grasp success on objects with complex geometries: for example, B1K meat canning (\texttt{T04}) and dish storage (\texttt{T11}) both have a Q-score of 0.000 (Appendix~\ref{app:scores}). Incorporating tactile sensing and contact-force feedback is a promising direction to strengthen collision recovery and dexterous grasping.

\section{Conclusion}
\label{sec:conclusion}

We presented \methodname{}, a generalist RUA framework for household mobile manipulation. Coupling multimodal spatial prompts and lightweight language priors with switchable goal-level and motion-level primitives enables a single general-purpose M-LLM to coordinate cross-room search and bimanual manipulation without per-task fine-tuning or task-ID routing. Evaluations across two household robot benchmarks, BEHAVIOR-1K and RobotAgentBench, confirm clear gains over generalist RUA baselines and distinct contributions from the spatial prompts, language priors, and two-tier primitives.

Our experiments validate the effectiveness of M-LLM agents as robot control policies, showing that a single agent can generalize zero-shot across diverse mobile manipulation tasks. Based on these results, we view the RUA paradigm as a viable path toward generalist embodied intelligence. At the same time, deploying current RUA policies in the real world still faces insufficient control frequency and high response latency. In addition, relying on vision and proprioception may limit the upper bound of embodied intelligence systems. Addressing these challenges will be the focus of our future work.

\clearpage
{\small
\setlength{\bibsep}{0pt}
\phantomsection\addcontentsline{toc}{section}{\refname}
\bibliographystyle{ieeenat_fullname}
\bibliography{references}
}
\clearpage
\appendix

\section{Platform Interfaces and Runtime Configuration}
\label{app:config}

Table~\ref{tab:platforms} contrasts our R1 Pro v2 implementation on B1K with the AgiBot G1 implementation evaluated on RAB~\cite{mao2026robotagentbench}. Both platforms follow the same observation, primitive selection, and execution-receipt loop while retaining their respective robot embodiments and low-level controllers.

\begin{table}[htbp]
  \centering\small
  \caption{\textbf{Platform interfaces and low-level control stacks across B1K and RAB.} Both embodiments share the \methodname{} decision-feedback architecture while retaining native sensor and controller interfaces.}
  \label{tab:platforms}
  \setlength{\tabcolsep}{4.5pt}
  \begin{tabularx}{\textwidth}{@{}L{.15\textwidth}>{\hsize=1.06\hsize\raggedright\arraybackslash}X>{\hsize=0.94\hsize\raggedright\arraybackslash}X@{}}
    \toprule
    \tablehead{Component} & \tablehead{B1K (R1 Pro v2)} & \tablehead{RAB (AgiBot G1)} \\
    \midrule
    Robot and control & R1 Pro v2, 27-D action, 65-D proprioception, 30~Hz & AgiBot G1, 22-D action, 23-D state, 20~Hz \\
    Spatial inputs & Head RGB-D, dual-wrist RGB, online SLAM and TSDF map & Head and dual-wrist RGB, public occupancy grid, multi-view localization \\
    Navigation and \mbox{manip.} & Collision-aware planar path planning (graph-seeded trajectory optimization and MPC via cuRobo) and numerical IK with self-collision filtering and joint interpolation (RoboHarness) & Collision-aware planar path planning (grid A$^{\ast}$ with segment merging) and numerical IK (damped least-squares) with self-collision filtering and joint paths \\
    Policy inputs & $2\times2$ composite view, public state, task and skill manuals & Multi-camera views, map, robot state, and tool execution receipts \\
    \bottomrule
  \end{tabularx}
\end{table}

\paragraph{Navigation and Contact Execution on B1K.}
B1K goal-level navigation takes target base coordinates or headings in the map frame and plans collision-aware planar routes using cuRobo~\cite{sundaralingam2026curobov2}. At the start of each navigation call, all four torso joints and both arms are locked at their measured configuration while a model predictive controller (MPC) updates base velocities from live pose, velocity, and spline lookahead. Observed obstacles enter the optimization cost, whereas unexpected physical contact between the robot (or a held object) and the environment triggers immediate stopping after filtering out normal wheel-ground support and intended finger grasping. Self-collision, joint and dynamic limits, localization validity, and a 2-second simulated-time zero-progress timeout are checked independently. When blocked, the controller clears the pending goal and returns control to the policy for explicit recovery selection.

B1K manipulation builds on the RoboHarness R1 Pro v2 robot and end-effector primitives~\cite{roboharness2026}. The grasp planner back-projects a selected head-image pixel onto the current depth surface, filters candidate poses by visible occupancy, finger clearance, and IK feasibility, and returns a \texttt{plan\_id} that the execution primitive tracks through pre-grasp and approach waypoints. Gripper closure is invoked explicitly by the policy, followed by incremental lifting and visual verification of object motion. Candidate filtering checks local approach geometry without guaranteeing swept-volume collision avoidance across joint interpolation. Point-to-point relational primitives allow the policy to specify alignment between a held point and an external target feature without explicitly computing world-frame offsets.

\paragraph{B1K Action Space and Mapping Configuration.}
The 27-D action vector on R1 Pro v2 comprises 3-D base velocity, 4-D torso targets, 8-D joint targets per arm, and 2-D per-finger forces ($\pm20$~N) per gripper, paired with 65-D proprioceptive state. Standard end-effector tools hold the eighth arm joint (\texttt{J8}) and torso yaw at zero, updating manipulation targets at 30~Hz while navigation splines maintain 6~Hz knot spacing tracked by 30~Hz velocity feedback. The navigation controller receives only two booleans (\texttt{available} and \texttt{collision}) from the contact filter without object identities or contact coordinates.

All B1K experiments run in OmniGibson v3.9.1. Across all evaluated episodes, the online TSDF voxel resolution is 5~cm, visual SLAM tracks 6~Hz head RGB-D frames, and upper-body tilt exceeding $25^\circ$ (via FK) pauses visual tracking and persistent map fusion.

\paragraph{B1K Episode Budgets.}
Both GPT-6.1-sol and GPT-6.2-sol run with episode-persistent context, an active filesystem sandbox, per-task seed $202611050+10000t$, a 1800-second query/startup timeout, and a 600-second teardown limit. Episodes reaching the wall-clock limit (29 of 100 tasks under GPT-6.2-sol, and 8 vs.\ 9 on \texttt{T00}--\texttt{T19} under GPT-6.2-sol vs.\ GPT-6.1-sol) are scored by their native terminal state, with one query-timeout episode (\texttt{T48}) scored as 0.000. Per-episode runtime and token-consumption breakdowns over all 100 B1K tasks are reported in Appendix~\ref{app:efficiency} (Table~\ref{tab:efficiency}).

\paragraph{RAB Configuration.}
In the RAB AgiBot G1 setup~\cite{mao2026robotagentbench}, the robot executes 20-D joint targets and 2-D base velocities at 20~Hz with 20-D joint and 3-D planar base state feedback. Head and dual-wrist RGB streams are paired with a 4~cm public occupancy grid, using same-frame multi-view triangulation for localization, grid A$^{\ast}$ path planning with segment merging for navigation, and damped least-squares IK for arm motion. For the GPT-6.2-sol evaluation across all 37 tasks (Table~\ref{tab:rab-leaderboard}), initial-state counts are allocated adaptively to reflect inter-trial variance: each task is evaluated on at least two initial states, a third state is added whenever the score-rate difference between the first two runs exceeds a 25-percentage-point threshold, and three tasks receive further runs, yielding 100 initial states in total (16 tasks with 2 states, 18 with 3, 2 with 4, and 1 with 6). Cross-backbone comparisons use the strictly paired set of 37 common initial states, one per task (Tables~\ref{tab:model-effects} and \ref{tab:rab-full}).

\section{Per-Task Scores and Evaluation Breakdowns}
\label{app:scores}

Across all 100 B1K tasks (\texttt{T00}--\texttt{T99}), \methodname{} (0.5485 mean Q-score, 42.00\% SR) scores higher than the public RoboHarness V2 archive~\cite{qu2026roboharness} (0.4572 mean Q-score, 26.00\% SR under GPT-6 Astra medium, OmniGibson v3.9.3, instance 301, seed 0) on 36 tasks, ties on 45, and scores lower on 19. Table~\ref{tab:per-task} details per-task Q-scores on the 20-task diagnostic subset (\texttt{T00}--\texttt{T19}), where RoboHarness V2 averages 0.4105 (4 successes, with \texttt{T08} estimated from its published video).

\begin{table}[htbp]
  \centering\scriptsize
  \caption{\textbf{Per-task Q-scores ($\uparrow$) on B1K \texttt{T00}--\texttt{T19}.} Between the two \methodname{} backbones, GPT-6.2-sol scores higher on 9 tasks and ties on 11 tasks (\texttt{RH}: public RoboHarness V2 trajectories).}
  \label{tab:per-task}
  \setlength{\tabcolsep}{2.2pt}
  \renewcommand{\arraystretch}{1.04}
  \begin{tabular*}{\linewidth}{@{\extracolsep{\fill}}llccc@{}}
    \toprule
    \tablehead{ID} & \tablehead{Task Name} & \tablehead{\methodname{} (GPT-6.1-sol)} & \tablehead{\methodname{} (GPT-6.2-sol)} & \tablehead{RH} \\
    \midrule
    T00 & \texttt{turning\_on\_radio} & 1.000 & 1.000 & 1.000 \\
    T01 & \texttt{picking\_up\_trash} & 1.000 & 1.000 & 1.000 \\
    T02 & \texttt{putting\_away\_Halloween\_decor.} & 0.714$^{\dagger}$ & 1.000 & 1.000 \\
    T03 & \texttt{cleaning\_up\_plates\_and\_food} & 0.286$^{\dagger}$ & 0.286$^{\dagger}$ & 0.571 \\
    T04 & \texttt{can\_meat} & 0.000$^{\dagger}$ & 0.000$^{\dagger}$ & 0.000 \\
    T05 & \texttt{setting\_mousetraps} & 1.000 & 1.000 & 0.667 \\
    T06 & \texttt{hiding\_Easter\_eggs} & 1.000 & 1.000 & 1.000 \\
    T07 & \texttt{picking\_up\_toys} & 0.500$^{\dagger}$ & 0.833 & 0.833 \\
    T08 & \texttt{rearranging\_kitchen\_furniture} & 0.250$^{\dagger}$ & 0.500$^{\dagger}$ & 0.500$^{\ast}$ \\
    T09 & \texttt{putting\_up\_Christmas\_decor.} & 0.111$^{\dagger}$ & 0.111$^{\dagger}$ & 0.222 \\
    T10 & \texttt{set\_up\_a\_coffee\_station} & 0.167 & 0.500$^{\dagger}$ & 0.333 \\
    T11 & \texttt{putting\_dishes\_away} & 0.000$^{\dagger}$ & 0.000$^{\dagger}$ & 0.000 \\
    T12 & \texttt{preparing\_lunch\_box} & 0.167 & 0.333$^{\dagger}$ & 0.167 \\
    T13 & \texttt{loading\_the\_car} & 0.000 & 0.000$^{\dagger}$ & 0.000 \\
    T14 & \texttt{carrying\_in\_groceries} & 0.000 & 1.000 & 0.250 \\
    T15 & \texttt{bringing\_in\_wood} & 0.333$^{\dagger}$ & 1.000 & 0.000 \\
    T16 & \texttt{moving\_boxes\_to\_storage} & 0.000$^{\dagger}$ & 1.000 & 0.000 \\
    T17 & \texttt{bringing\_water} & 0.333 & 0.333 & 0.000 \\
    T18 & \texttt{tidying\_bedroom} & 1.000 & 1.000 & 0.667 \\
    T19 & \texttt{outfit\_a\_basic\_toolbox} & 0.000 & 1.000 & 0.000 \\
    \bottomrule
  \end{tabular*}
  \par\vspace{2.5pt}
  \begin{minipage}{\linewidth}\footnotesize
    $^{\dagger}$Episode reached the wall-clock cutoff and is scored by its native terminal state. $^{\ast}$Estimated from the published RoboHarness video.
  \end{minipage}
\end{table}

Table~\ref{tab:rab-full} lists raw achieved and maximum points for each of the 37 paired RAB initial states, with percentage rates computed against each episode's maximum score.

\begin{table}[htbp]
  \centering\footnotesize
  \caption{\textbf{Per-task paired scores (Score/Max $\uparrow$) on RAB.} Across 37 common initial states (\texttt{Inst.\ ID}: initial-state index), \methodname{} (GPT-6.2-sol) achieves a higher score rate on 21 tasks, ties on 13, and scores lower on 3 under the official RAB evaluation~\cite{mao2026robotagentbench}.}
  \label{tab:rab-full}
  \setlength{\tabcolsep}{6pt}
  \renewcommand{\arraystretch}{0.91}
  \begin{tabular}{@{}lcrr@{}}
    \toprule
    \tablehead{Task} & \tablehead{Inst.\ ID} & \tablehead{\methodname{} (GPT-6.1-sol)} & \tablehead{\methodname{} (GPT-6.2-sol)} \\
    \midrule
    \multicolumn{4}{@{}l}{\textit{Manipulation}} \\
    Toast bread & 4 & 6.7/15 & 7.7/15 \\
    Deliver dining tray$^{\ast}$ & 4 & 9.3/12.3 & 1.5/6.5 \\
    Clear table trash & 5 & 8.5/28.5 & 19.5/28.5 \\
    Clean tablecloth & 4 & 11.3/13.5 & 10.5/13.5 \\
    Fold away tablecloth & 4 & 2/5 & 1/5 \\
    Transfer fridge to cooler & 4 & 0.2/22.5 & 5.7/22.5 \\
    Hang hat$^{\ast}$ & 4 & 1/10.5 & 6/11.1 \\
    Microwave heat and retrieve & 4 & 1.8/14 & 1.8/14 \\
    Pack items & 4 & 1.5/8.5 & 1.5/8.5 \\
    Make coffee & 4 & 3.2/25.5 & 11.83/25.5 \\
    Set tableware & 4 & 4.5/19.5 & 14.5/19.5 \\
    Retrieve item from drawer & 4 & 0/10 & 5.7/10 \\
    Move sofa item to coffee table & 4 & 1.5/7.5 & 4.5/7.5 \\
    Move sofa item to drawer & 4 & 1.5/10 & 2.5/10 \\
    Spread tablecloth & 4 & 1/5 & 3/5 \\
    Place wooden tray$^{\ast}$ & 4 & 2/25.5 & 48.5/51.5 \\
    Put table items into basket & 5 & 1.5/8.5 & 1.5/8.5 \\
    Wipe table & 4 & 8/8 & 8/8 \\
    \addlinespace[2pt]
    \multicolumn{4}{@{}l}{\textit{Discovery}} \\
    Receive guests & 23 & 0/12 & 12/12 \\
    Prepare dinner & 4 & 0/13 & 11/13 \\
    Prepare to go out & 4 & 9/10 & 10/10 \\
    Tidy room & 4 & 0/10 & 10/10 \\
    \addlinespace[2pt]
    \multicolumn{4}{@{}l}{\textit{Reasoning}} \\
    Select beverage & 4 & 0/1 & 1/1 \\
    Select snack & 5 & 1/1 & 1/1 \\
    Select item on sofa & 4 & 1/1 & 1/1 \\
    Select trash & 4 & 1/1 & 1/1 \\
    \addlinespace[2pt]
    \multicolumn{4}{@{}l}{\textit{Recovery}} \\
    Coffee bag manipulation recovery & 24 & 0/6 & 5/6 \\
    Shelf drink recovery & 4 & 0/4 & 3.5/4 \\
    Sofa item transport recovery & 5 & 1/7.5 & 1/7.5 \\
    Table clearing missed-grasp recovery & 5 & 6/9.5 & 6/9.5 \\
    Table clearing tipped-cup recovery & 4 & 6.4/9.5 & 6.4/9.5 \\
    \addlinespace[2pt]
    \multicolumn{4}{@{}l}{\textit{Robustness}} \\
    Coffee bag under disturbance & 4 & 1/7 & 1/7 \\
    Coffee bag and machine disturbance & 4 & 1/7 & 2/7 \\
    Press coffee button under lighting & 4 & 2/6 & 4/6 \\
    Operate coffee machine under push & 4 & 2/7 & 2/7 \\
    Place wooden tray under disturbance & 4 & 0/5 & 0/5 \\
    Place wooden tray under lighting & 5 & 8/13 & 11.5/13 \\
    \bottomrule
  \end{tabular}
  \par\vspace{2.5pt}
  \begin{minipage}{\linewidth}\footnotesize
    $^{\ast}$Maximum points for \emph{Place wooden tray} (base 2/25.5 for GPT-6.1-sol and 22.5/25.5 for GPT-6.2-sol), \emph{Deliver dining tray} (base 3.5/6.5 and 1.5/6.5), and \emph{Hang hat} (base 1/10.5 and 6/10.5) include behavior-triggered navigation bonus segments. Recomputing strictly over base manipulation denominators yields Manipulation means of 28.28 (GPT-6.1-sol) and 49.01 (GPT-6.2-sol), and five-dimension averages of 35.98 and 69.17.
  \end{minipage}
\end{table}
\FloatBarrier

\section{Runtime Latency and Token Consumption}
\label{app:efficiency}

We analyze runtime overhead, decision frequency, and token consumption across all 100 B1K tasks (\texttt{T00}--\texttt{T99}) under \methodname{} (GPT-6.2-sol) in Table~\ref{tab:efficiency}. Across 27,652 closed-loop decision turns (42,616 underlying model responses), the 100-task suite consumes 10.151B total tokens, averaging 276.5 decision turns, 101.51M total tokens, and 170.7 wall-clock minutes per episode. Normalizing by decision count yields a per-turn footprint of 367.1K tokens/decision, of which only 4.38K tokens/decision are uncached incremental inputs and 201.5 tokens/decision are generated outputs (including 88.4 reasoning tokens/decision, 43.9\% of output).

\begin{table}[htbp]
  \centering\small
  \caption{\textbf{Per-episode runtime and token consumption on B1K (\texttt{T00}--\texttt{T99}).} Metrics are averaged over all 100 tasks using \methodname{} (GPT-6.2-sol) and partitioned by native episode completion (42 succeeded vs.\ 58 incomplete), reporting both per-episode totals and decision-normalized rates (\texttt{/ Decision}).}
  \label{tab:efficiency}
  \setlength{\tabcolsep}{4pt}
  \begin{tabular*}{\linewidth}{@{\extracolsep{\fill}}lrrrrrr@{}}
    \toprule
    & \multicolumn{2}{c}{\textbf{Succeeded ($n=42$)}} & \multicolumn{2}{c}{\textbf{Incomplete ($n=58$)}} & \multicolumn{2}{c}{\textbf{All 100 Tasks}} \\
    \cmidrule(lr){2-3}\cmidrule(lr){4-5}\cmidrule(lr){6-7}
    Cost Metric (Unit: Per Ep.\ / Per Dec.) $\downarrow$ & Per Ep. & \multicolumn{1}{r}{/ Dec.} & Per Ep. & \multicolumn{1}{r}{/ Dec.} & Per Ep. & \multicolumn{1}{r}{/ Dec.} \\
    \midrule
    Wall-clock time (min / s) & 104.8 & 31.9 & 218.5 & 39.2 & 170.7 & 37.0 \\
    \quad M-LLM inference wait (min / s) & 72.1 & 21.9 & 168.9 & 30.3 & 128.2 & 27.8 \\
    \quad Controller planning and perception (min / s) & 28.3 & 8.6 & 41.3 & 7.4 & 35.8 & 7.8 \\
    \quad Simulator stepping (min / s) & 4.4 & 1.4 & 8.3 & 1.5 & 6.7 & 1.4 \\
    Decision turns (count) & 197.1 & -- & 334.0 & -- & 276.5 & -- \\
    \midrule
    Total tokens (M / K) & 70.59 & 358.1 & 123.90 & 370.9 & 101.51 & 367.1 \\
    Cached input tokens (M / K) & 69.69 & 353.6 & 122.37 & 366.3 & 100.24 & 362.5 \\
    Uncached input tokens (M / K) & 0.857 & 4.35 & 1.468 & 4.39 & 1.211 & 4.38 \\
    Output tokens (K / tok.) & 40.63 & 206.1 & 66.63 & 199.5 & 55.71 & 201.5 \\
    \quad Reasoning subset (K / tok.) & 17.39 & 88.2 & 29.54 & 88.4 & 24.44 & 88.4 \\
    Prompt cache hit rate (\%) & 98.78 & -- & 98.81 & -- & 98.81 & -- \\
    \bottomrule
  \end{tabular*}
  \par\vspace{2.5pt}
  \begin{minipage}{\linewidth}\footnotesize
    Per-decision rates (\texttt{/ Dec.}) divide each subset's aggregate runtime or billed token count by its total decision turns (8,278 succeeded, 19,374 incomplete, and 27,652 overall). Output tokens include reasoning tokens, and zero-input context-compaction metadata events are excluded from billed counts.
  \end{minipage}
\end{table}

Table~\ref{tab:efficiency} highlights three operational properties of the episode-persistent RUA loop on B1K. First, per-decision token cost stays nearly invariant regardless of task outcome: incomplete episodes consume 1.76$\times$ as many total tokens per episode as succeeded episodes (123.90M vs.\ 70.59M), yet their decision-normalized usage is almost identical at 370.9K versus 358.1K total tokens/decision, 4.39K versus 4.35K uncached input tokens/decision, and 199.5 versus 206.1 output tokens/decision. Higher episode cost on unfinished runs therefore stems from extended decision horizons (334.0 vs.\ 197.1 turns) rather than per-turn prompt growth. Second, episode-persistent prefix reuse achieves a 98.81\% overall prompt cache hit rate (per-episode median 98.81\%, range 91.1\%--99.0\%), confining fresh uncached input to 1.211M tokens per episode (4.38K tokens/decision) even over multi-hundred-turn episodes. Third, waiting on M-LLM inference dominates wall-clock runtime at 128.2 minutes per episode (75.1\% of wall-clock time, or 27.8~s/decision), followed by controller-side planning and perception at 35.8 minutes (21.0\%, 7.8~s/decision), whereas physics simulation requires only 6.7 minutes (3.9\%, 1.4~s/decision).
\FloatBarrier

\section{Model Inputs, Prompt Format, and Task Priors}
\label{app:inputs}

On B1K, \methodname{} interacts with the M-LLM through five structured prompt templates organized into the four message blocks shown below (review and format feedback share one block). The initial episode turn supplies the task instruction, static natural-language task priors (Section~\ref{sec:method}), registered primitive skill names, and the one-time public-state field schema covering map-frame base pose, torso joint angles, chest height and pitch, dual-arm joint and end-effector kinematics, SLAM tracking epoch, single-arm reachability bounds, and $2\times2$ panel layout geometry. Every subsequent decision turn supplies only the observation index, simulation step, file path and SHA-256 digest of the synchronized public-state JSON file, top-down TSDF viewport bounds, and the concise three-field receipt of the preceding primitive (\texttt{status}, \texttt{ok}, and \texttt{reached}), paired with one $2\times2$ composite image (top-left head view with reachability mask, top-right top-down TSDF map, bottom-left left wrist, bottom-right right wrist). Detailed controller diagnostics remain accessible on demand via read-only state queries, and read-only pixel-to-3D back-projection is bound to the current observation ID so image pixels, depth, and robot kinematics stay aligned.

\begin{scenepriorcard}{Structured Closed-Loop Prompt Format (B1K)}
\priorbubble{priorbarA}{System Policy (Thread Initialization)}{Provides \texttt{\textdollar\{context\_policy\}} rules and instructs the M-LLM to operate strictly from public observations and single-call \texttt{robo} primitives (with literal arguments or \texttt{OPEN}/\texttt{CLOSE}/\texttt{KEEP}, returning no explanations, Markdown, or task macros), query current public state fields via \texttt{b1k\_public.read\_state}, invoke same-frame pixel back-projection via \texttt{b1k\_public.back\_project}, verify grasps after lifting, and leave episode termination to the native evaluator.}
\priorbubble{priorbarB}{Episode Context (Initial Turn)}{Supplies \texttt{\textdollar\{session\}}, verbatim \texttt{\textdollar\{task\}} goal, static \texttt{\textdollar\{task\_instructions\}} (natural-language room layout, object location, and task notes priors), natively loaded \texttt{\textdollar\{rua\_skills\}} skill names, and the public-state field dictionary.}
\priorbubble{priorbarC}{Decision Prompt (Routine Turns)}{Supplies \texttt{\textdollar\{observation\_id\}}, \texttt{\textdollar\{step\}}, synchronized state JSON \texttt{\textdollar\{state\_file\}} and \texttt{\textdollar\{state\_sha256\}}, TSDF map \texttt{\textdollar\{viewport\}}, and previous execution status \texttt{\textdollar\{previous\}} (\texttt{status}/\texttt{ok}/\texttt{reached}), alongside one $2\times2$ composite image.}
\priorbubble{priorbarA}{Review and Format Feedback}{Optional trajectory review passes \texttt{\textdollar\{review\_id\}}, \texttt{\textdollar\{observation\_id\}}, state file path/digest, \texttt{\textdollar\{details\}}, and a multi-view Unified Robot Description Format (URDF) preview expecting \texttt{accept}, revised waypoints, or \texttt{reject}. Malformed-reply recovery sends only \texttt{\textdollar\{kind\}}, \texttt{\textdollar\{identifier\}}, and \texttt{\textdollar\{error\}} without resending prior observations or images.}
\end{scenepriorcard}

Natural-language task priors appended to the initial instruction provide only high-level spatial layout, object location, and task notes for early exploration, whereas contact poses and collision-aware trajectories are solved online from live observations. Across evaluated episodes, our released interaction trace archive stores frozen prompt templates, skill manuals, per-turn $2\times2$ composite and raw camera observations, public-state JSON snapshots, model queries and responses, issued primitive calls, complete controller receipts, and per-episode SHA-256 verification manifests.

\end{document}